\documentclass[letterpaper]{article}
\usepackage[preprint]{aaai2027}
\usepackage[hyphens]{url}
\usepackage{graphicx}
\usepackage{natbib}
\usepackage{caption}
\usepackage{booktabs}
\title{Mental Chronometry for Vision-Language Models:\\Claims of Spatial Simulation Need Controlled Cost Curves}
\author{Tirtho Roy, Ushashi Bhattacharjee}
\affiliations{Iowa State University, Ames, Iowa, USA}
\begin{document}
\maketitle
\begin{abstract}
Vision-language models are now evaluated on mental rotation tests, and they are increasingly described in the language of imagery. However, accuracy alone cannot show that a model simulates, imagines or mentally transforms space, because different processes can produce the same accuracy curve. A rising cost curve is not sufficient either, since a model may narrate a rotation, or retry a hard item, without updating any spatial state. We argue that such a mechanism claim should rest on how the reasoning cost of the model changes with the size of a controlled transformation, together with tests that exclude the rival explanations of that change. Building on mental chronometry, we specify a measurement contract, four rival accounts, five tests and a ladder that ties each permitted claim to the tests it has passed. Moreover, a short analysis shows that fixed-cost retries produce a rising curve with no per-degree work, and we derive two checks that separate this account from stepwise updating. The proposal applies only to mechanism claims, and it treats a steep curve as a description rather than a merit.
\end{abstract}

\begin{flushleft}
\textbf{Venue:} AAAI 2027 Workshop on Geometric and Spatial Reasoning in Vision-Language Models (GSR-VLM)\\
\textbf{Project page:} \url{https://mental-chronometry.github.io/}
\end{flushleft}

\section{Introduction}
Vision-language models (VLMs) are increasingly evaluated on mental rotation tests. In a 2026 comparison with an online sample of 430 people who received the same instructions, ChatGPT-5 and Gemini 3 fell at percentile ranks of 0 to 7 on most mental rotation tests and conditions \citep{lesigang2026}. At the same time, the vocabulary of imagery has entered model design, and one 2025 preprint presents a ``Machine Mental Imagery'' framework in which a VLM decodes latent visual tokens alongside text \citep{yang2025}. Accuracy scores, however, support a statement about the task and leave the underlying process open, since a feature match, a coordinate calculation and an image-like transformation can all reach the same answers. We therefore argue that a mechanism claim requires a second dependent variable. The classic mental rotation experiments of Shepard and Metzler obtained such a variable: response time grew linearly with angular difference, and the line was the same for rotations in the viewing plane and in depth, as summarized by \citet{khazoum2026}. For models that reason before answering, the number of reasoning tokens provides a measurable counterpart to response time. Our thesis is conditional: \emph{when authors make a claim about spatial mechanism, they should report the cost function over a controlled transformation magnitude together with the tests that exclude its rivals, and they should limit the claim to what those tests support.}

\begin{figure*}[t]
\centering
\includegraphics[width=\textwidth]{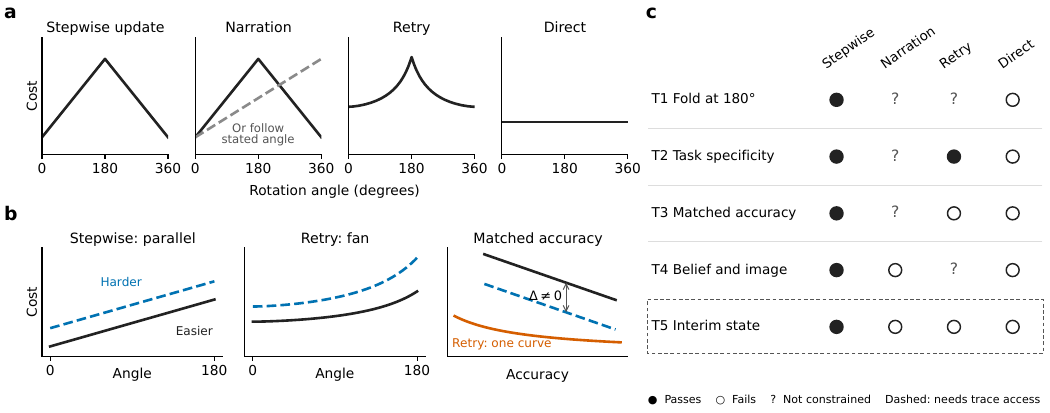}
\caption{Proposed chronometric inference, drawn with hypothetical curves and no measured data. (a) Cost over rotation angle under four rival accounts. (b) Angle crossed with an angle-independent difficulty: stepwise update gives parallel lines, and retry gives a fan. (c) Predicted test outcomes.}
\label{fig:main}
\end{figure*}

Reasoning-token counts have already been studied as a behavioral measure. \citet{devarda2025} showed that they predict human response times across seven reasoning tasks, and \citet{wick2026}, in a preprint, used token slopes over display size as a reaction-time analog for visual search in VLMs while noting that narration may account for part of a slope. Closer to spatial reasoning, \citet{lian2025} reported token use that grows with transformation complexity in dynamic spatial tasks and interpreted this growth as inefficiency. Mental rotation has also been studied in these models. \citet{budny2025} related model accuracy to human response time across angles, and \citet{ren2026} identified an angle-related direction in the hidden states of one model, ablated it, and cautioned against a strong claim of human-like rotation. Building upon these studies, we contribute a specification for transformation tasks that states how to measure cost, which rivals a slope leaves open, which tests separate them, and what each outcome licenses. Psychology debated these inferences for decades, and we adopt both its method and its objections.

\section{Why a Slope Does Not Settle the Question}
The imagery debate provides the central warning. In his classic analysis of imagery, Anderson argued that different representations can be made to yield identical behavioral predictions. Pylyshyn, in his tacit-knowledge critique, argued that rotation and scanning times may instead reflect tacit knowledge: subjects take their task to be the simulation of an event and make the process run as they believe the event would run. More recently, a 2025 opinion letter proposed to reopen the dispute between depictive and propositional accounts \citep{lebon2025}. A language model trained on human text has an even shorter route to such behavior, since it has read how rotation is described. \citet{vankov2026} make the general form of this point for reasoning traces, suggesting that models trained on longer demonstrations for harder problems may reproduce that pattern without allocating more computation. In reply, \citet{devarda2026reply} report that higher reasoning effort raised mean accuracy across 33 tasks, and the exchange remains open.

Human data provide a second warning. \citet{khazoum2026} let participants rotate objects with a joystick and observed a few ballistic actions, typically one. Their model produces a roughly linear time curve up to 120 degrees because larger disparities more often require an action, although it does not explain the rise from 120 to 180 degrees. Consequently, a linear curve need not indicate continuous rotation, even in people. For this reason, we speak of \emph{stepwise state update}, a claim about sequential dependence, and leave the representational format open.

\section{Four Accounts of One Slope}
Figure~\ref{fig:main}a shows the four rival accounts. Under \textbf{stepwise update}, each increment of magnitude requires a further update to a represented state, which may be image-like or a list of coordinates. \citet{lian2025} describe one model that maps a structure to coordinates and reasons over them in language, and we count that strategy as stepwise update. Under \textbf{narration}, trace length follows a learned way of describing the task, and no state is updated. Because narration can copy the stepwise curve, a slope alone cannot separate these two accounts. Under \textbf{retry}, the model repeats or verifies a fixed-cost attempt until it accepts an answer, so that cost follows difficulty. Finally, under \textbf{direct} solution, a forward pass or a single tool call solves the item at constant visible cost. Notably, \citet{mason2025} probed vision transformers layer by layer and found that intermediate layers performed best on mental-rotation tasks, with no serial trace involved. In addition, \citet{budny2025} report near-perfect accuracy on rotation when a model can call image tools, although tools do not guarantee success: a reasoning model paired with a module that renders and rotates three-dimensional (3D) models reached at most 62.5\% in the preprint of \citet{hayashi2026}.

Retry deserves a formal statement, because a slope without per-degree work is the least obvious of these outcomes. Let $m$ denote magnitude and $d$ an angle-independent difficulty factor such as image noise. Suppose that attempts are independent, that each attempt costs $k$ and succeeds with probability $s=p(m)\,q(d)$, that success is recognized without error, and that a fixed overhead $a$ applies. With no budget cap, the expected cost is
\begin{equation}
\mathrm{E}[C\mid m,d]=a+\frac{k}{p(m)\,q(d)}.
\label{eq:retry}
\end{equation}
Cost therefore rises with $m$ whenever $p$ falls, although no step corresponds to a degree. Now take magnitudes $m_1<m_2$ and difficulties $d_1<d_2$, let $p$ and $q$ be decreasing, write $p_i=p(m_i)$ and $q_j=q(d_j)$, and define the interaction contrast $I$ as the angle effect at $d_2$ minus the angle effect at $d_1$. Equation~\ref{eq:retry} then gives
\begin{equation}
I=k\Big(\frac{1}{p_2}-\frac{1}{p_1}\Big)\Big(\frac{1}{q_2}-\frac{1}{q_1}\Big)>0,
\label{eq:int}
\end{equation}
which corresponds to the fan in Figure~\ref{fig:main}b. In contrast, a two-stage account with $\mathrm{E}[C]=a+bm+cd$ gives $I=0$. This contrast follows the logic of the additive-factors method of Sternberg, with the limits that Sternberg himself stated: additivity supports serial stages with selective influence but does not imply them. Moreover, if noise slows each update, a stepwise process also shows an interaction, so the parallel lines in Figure~\ref{fig:main}b assume selective influence. Additivity thus counts against simple retry, whereas an interaction leaves the question open.

A cap of $K$ attempts invalidates Equation~\ref{eq:int}, and $I$ can become negative near the ceiling. Nevertheless, a second prediction holds under the cap. Accuracy is $A=1-(1-s)^K$ and expected cost is $a+kA/s$. Both quantities depend on $(m,d)$ only through $s$, and $A$ is strictly increasing in $s$, so that
\begin{equation}
\mathrm{E}[C\mid m,d]=g(A(m,d))
\label{eq:acc}
\end{equation}
for one function $g$. Under retry, cost is therefore a function of accuracy alone, and two conditions with equal accuracy should have equal cost. Let $\Delta$ denote the cost of a large-angle, low-noise cell minus that of an accuracy-matched small-angle, high-noise cell. Retry predicts $\Delta=0$, whereas a stepwise account gives $\Delta\neq0$ unless the two costs cancel by chance. This result assumes independent attempts and no false acceptance, and a model that abandons hard items violates it, since reasoning effort can decline near an accuracy collapse \citep{shojaee2025}. We verified these identities by simulation.

\section{A Measurement Contract}
\textbf{Magnitude.} The primary variable $m$ is the smallest rotation angle between two poses, in degrees, sampled on a grid fixed in advance with the same objects at every angle, so that image content does not vary with $m$. Beyond rotation, other tasks can use the shortest path length under a declared move set, such as scan distance in image-scanning tasks or the number of moves in a construction step.

\textbf{Cost.} We define the cost $C$ as the number of reasoning tokens emitted before the final answer on one trial, and tool-using systems report their calls separately. We exclude wall-clock time, which depends on serving load. We treat token count as a behavior of the model rather than as computation, because transformers can use meaningless filler tokens \citep{pfau2024} and models trained from scratch on corrupted traces can match those trained on correct ones \citep{valmeekam2026}. Authors should also report the share of trials with no reasoning tokens, since a model that declines to deliberate is invisible on this axis \citep{wick2026}.

\textbf{Slope.} The all-trial slope $\beta$ is the fitted change in median cost per degree across angle bins, in tokens per degree, with a bootstrap interval that resamples stimuli. The relative slope divides $\beta$ by the median cost at zero angle, in units of inverse degrees, and it is the only form to compare across models, since absolute token scale depends on training and decoding \citep{wick2026}. A correct-trial slope is reported separately and named as such, because it is conditional on success. Selection matters here, as failed attempts were longer than successful ones in an analysis pooled across models on a visual abstraction task \citep{wang2026}, so correct-only curves may understate cost at large angles. Furthermore, slopes are interpreted only over bins where accuracy exceeds chance by a declared margin. Model accuracy on rotated pairs can fall sharply beyond about 75 degrees \citep{budny2025}, and cost on trials that amount to guessing says little about any transformation.

\textbf{Budget.} Budgets are fixed and reported, because a reasoning-effort setting may act as a ceiling rather than a dial \citep{huwang2026}. A trial that reaches the limit is right-censored and stays in the analysis. Medians remain defined while fewer than half of the trials in a bin are censored. Bins beyond that point are marked as lower bounds and excluded from the fit.

\textbf{Observability.} Open-weight models expose both traces and hidden states. In contrast, a hosted model may report only a token count, which supports T1 to T4 and excludes T5. A latent reasoner \citep{hao2024,yang2025} emits no countable trace unless its authors report latent steps. For such a model, the slope is unidentified, and a flat token curve says nothing about simulation. Recurrent vision models require yet another measure, such as the evidence-accumulation metric of \citet{goetschalckx2023}, which aligned with human response times on tasks that include mental simulation.

\section{Five Tests}
Each test returns pass, fail or inconclusive. An outcome is inconclusive when the interval contains both zero and the smallest effect of interest, or when censoring exceeds a declared share. All such rules are fixed before results are computed, and an inconclusive test does not advance a claim.

\textbf{T1, fold.} Sample the full circle of angles. Human response times peak near 180 degrees and are roughly symmetric around that angle, which is the evidence for rotation through the shortest angle, although Searle and Hamm caution that the surrounding assumptions are not all safe. A cost curve that keeps rising with the stated angle instead indicates a process tied to the stated number rather than to the spatial relation.

\textbf{T2, task specificity.} Ask a rotation-irrelevant question, such as the color of an end cube, about the same image pairs. In the image-scanning experiments of Kosslyn, Ball and Reiser, the distance effect disappeared when judgments did not have to rest on the image. Likewise, the slope should appear only in the task that demands the transformation.

\textbf{T3, matched accuracy.} Cross angle with noise and report $I$, $\Delta$ and the accuracy of each cell, so that readers can apply Equations~\ref{eq:int} and~\ref{eq:acc}.

\textbf{T4, belief and image.} Borst and colleagues told participants that they could reorient shapes in one step, and response times still rose linearly. We propose the same instruction for models, compared on relative slope so that a general reduction in verbosity does not count as a change. A second arm replaces the images with shuffled pixels while the prompt states the angle. Narration predicts that the slope moves with the instruction and survives the loss of the image, whereas a stepwise process predicts the reverse.

\textbf{T5, interim state.} Cooper's probe experiments, as summarized by \citet{khazoum2026}, found fast responses to test shapes shown at the orientation that the rotating image should have reached. In the model analog, we interrupt the trace at preset fractions of its median length and ask which rendered pose matches the current state, or we decode pose from hidden states with a probe trained on other objects. A pass requires poses that move in order along the shortest path, together with a causal check: changing the state at the midpoint should change the final answer as predicted, in the manner of truncation tests \citep{lanham2023} and ablations \citep{ren2026}. Because a trace can name intermediate angles without using them, and models do not always verbalize the information that influences their answers \citep{chen2025}, T5 tests use rather than mention.

\section{A Ladder for Claims}
We propose that every mechanism claim cite its rung. At \textbf{Rung 0}, accuracy only, the permitted claim is ``the model solves the task at these angles.'' At \textbf{Rung 1}, a nonzero slope, the claim becomes ``cost tracks magnitude.'' \textbf{Rung 2} requires passing T1 to T3 and permits ``cost is tied to transformation demand beyond difficulty.'' \textbf{Rung 3} also requires T4 and T5 and permits ``the evidence favors stepwise state update over the named rivals.'' No rung licenses ``analog'' or ``human-like,'' since those terms would require evidence of another kind, and passing every test still leaves an image-like format unestablished. A correct model with flat cost sits at rung 0 and is not deficient, because ``no serial cost is visible'' is the whole statement for that model. Benchmark papers that make no mechanism claim do not need any of this. Authors assign the rung from rules fixed in advance, reviewers check it against the reported tests, and a later failed replication lowers it.

To illustrate, consider two hypothetical models with identical accuracy at every angle, both with positive slopes. For model X, the slope vanishes under the one-step instruction and persists with shuffled pixels, so X remains at rung 1 and its traces read as narration. For model Y, the slope folds at 180 degrees, appears only in the mirror judgment, differs at matched accuracy, survives the instruction and disappears with shuffled pixels, which places Y at rung 2 until T5 is run. An accuracy table alone would have rated the two models as equal, yet we would expect them to differ on composed rotations and unseen object families.

The ladder has one loophole, since a developer could train a model to produce the curve. We therefore recommend against leaderboards for slope, and we recommend held-out objects, undisclosed instruction wording and the causal part of T5, which is the hardest to imitate. A steeper curve is not a better result, and the efficiency concern raised by \citet{lian2025} remains valid alongside the diagnostic use proposed here.

\section{Alternative Views}
\textbf{Interpretability is the better tool.} Intervention on hidden states gives stronger evidence, as \citet{ren2026} show on an open model. Chronometry complements such intervention rather than competing with it. Behavioral curves work on hosted models whose weights are closed, they name the rivals that a probe should separate, and T5 leaves the final decision to intervention.

\textbf{Tokens are not thought.} Traces can be unfaithful \citep{chen2025}, and \citet{hu2026letter} argues that their length may reflect performative scaffolding. In reply, \citet{devarda2026hu} state that their claims rest on the amount of computation rather than on trace content. Our position claims less than either side needs. Narration is one of our named rivals, and we treat token count as a behavior whose controlled variation has to be explained. Hidden computation limits the inference in one direction only, since a slope can be tested, whereas a flat curve is uninformative.

\textbf{The human comparison misleads.} \citet{dujmovic2026} observes that correlated travel times of a bird and a car say little about shared mechanism. We agree, and the tests above use no human data. Psychology contributes the designs, while inference proceeds by eliminating stated rivals within one model. Anderson's argument still applies here, since an unlisted account could pass, and every rung therefore names its rivals.

\section{What Would Count Against the Thesis}
We propose to compare the battery with its strongest alternative, namely a model's accuracy profile plus a difficulty regression, on held-out composed rotations, unseen object families and magnitudes beyond the tested grid. The general thesis fails if rung assignments do not predict this transfer better than accuracy does, or if rungs do not replicate across seeds and prompt paraphrases. Other outcomes would count against this implementation only. If token counts prove too unstable, latent step counts or tool calls may replace them, and if T3 fails to separate the accounts in practice, a different difficulty factor may be needed. This evaluation is proposed here and has not yet been run.

Accuracy tells the field whether a model reaches the answer, whereas a cost curve, tested against its rivals, tells the field something about the path. Spatial reasoning research can therefore begin to report both.

\bibliography{refs}

\begin{thebibliography}{25}
\providecommand{\natexlab}[1]{#1}

\bibitem[{Budny et~al.(2025)Budny, Ghods, Campbell, Marjieh, Joshi, Kumar, Cohen, Webb, and Griffiths}]{budny2025}
Budny, N.; Ghods, K.; Campbell, D.; Marjieh, R.; Joshi, A.; Kumar, S.; Cohen, J.~D.; Webb, T.~W.; and Griffiths, T.~L. 2025.
\newblock Visual serial processing deficits explain divergences in human and {VLM} reasoning.
\newblock \emph{Preprint, arXiv:2509.25142}.

\bibitem[{Chen et~al.(2025)Chen, Benton, Radhakrishnan, Uesato, Denison, Schulman, Somani, Hase, Wagner, Roger, Mikulik, Bowman, Leike, Kaplan, and Perez}]{chen2025}
Chen, Y.; Benton, J.; Radhakrishnan, A.; Uesato, J.; Denison, C.; Schulman, J.; Somani, A.; Hase, P.; Wagner, M.; Roger, F.; Mikulik, V.; Bowman, S.~R.; Leike, J.; Kaplan, J.; and Perez, E. 2025.
\newblock Reasoning Models Don't Always Say What They Think.
\newblock \emph{Preprint, arXiv:2505.05410}.

\bibitem[{de~Varda et~al.(2025)de~Varda, D'Elia, Kean, Lampinen, and Fedorenko}]{devarda2025}
de~Varda, A.~G.; D'Elia, F.~P.; Kean, H.; Lampinen, A.; and Fedorenko, E. 2025.
\newblock The cost of thinking is similar between large reasoning models and humans.
\newblock \emph{Proceedings of the National Academy of Sciences}.

\bibitem[{de~Varda et~al.(2026{\natexlab{a}})de~Varda, D'Elia, Kean, Lampinen, and Fedorenko}]{devarda2026hu}
de~Varda, A.~G.; D'Elia, F.~P.; Kean, H.; Lampinen, A.; and Fedorenko, E. 2026{\natexlab{a}}.
\newblock Reply to Hu: Reasoning traces need not be faithful to account for the cost of human thinking.
\newblock \emph{Proceedings of the National Academy of Sciences}, 123: e2606498123.

\bibitem[{de~Varda et~al.(2026{\natexlab{b}})de~Varda, D'Elia, Kean, Lampinen, and Fedorenko}]{devarda2026reply}
de~Varda, A.~G.; D'Elia, F.~P.; Kean, H.; Lampinen, A.; and Fedorenko, E. 2026{\natexlab{b}}.
\newblock Reply to Vankov et al.: Reasoning traces are linked to accuracy and capture key dimensions of problem complexity.
\newblock \emph{Proceedings of the National Academy of Sciences}, 123: e2603574123.

\bibitem[{Dujmovi\'c(2026)}]{dujmovic2026}
Dujmovi\'c, M. 2026.
\newblock No deep insights into the alignment between human and deep learning reasoning processes: Thoughts on de Varda et al. (2025).
\newblock \emph{Proceedings of the National Academy of Sciences}, 123: e2533685123.

\bibitem[{Goetschalckx et~al.(2023)Goetschalckx, Govindarajan, Ashok, Ahuja, Sheinberg, and Serre}]{goetschalckx2023}
Goetschalckx, L.; Govindarajan, L.~N.; Ashok, A.~K.; Ahuja, A.; Sheinberg, D.~L.; and Serre, T. 2023.
\newblock Computing a human-like reaction time metric from stable recurrent vision models.
\newblock In \emph{Advances in Neural Information Processing Systems}.
\newblock ArXiv:2306.11582.

\bibitem[{Hao et~al.(2024)Hao, Sukhbaatar, Su, Li, Hu, Weston, and Tian}]{hao2024}
Hao, S.; Sukhbaatar, S.; Su, D.; Li, X.; Hu, Z.; Weston, J.; and Tian, Y. 2024.
\newblock Training Large Language Models to Reason in a Continuous Latent Space.
\newblock \emph{Preprint, arXiv:2412.06769}.

\bibitem[{Hayashi and Hirata(2026)}]{hayashi2026}
Hayashi, S.~Y.; and Hirata, N. S.~T. 2026.
\newblock Limits of Spatial Imagery Reasoning in Frontier {LLM} Models.
\newblock \emph{Preprint, arXiv:2603.26779}.

\bibitem[{Hu(2026)}]{hu2026letter}
Hu, Y. 2026.
\newblock ``Thinking traces'' in large reasoning models: Cognitive cost or performative scaffolding?
\newblock \emph{Proceedings of the National Academy of Sciences}, 123: e2604554123.

\bibitem[{Hu and Wang(2026)}]{huwang2026}
Hu, Y.; and Wang, T. 2026.
\newblock Effort as Ceiling, Not Dial: Reasoning Budget Does Not Modulate Cognitive Cost Alignment Between Humans and Large Reasoning Models.
\newblock \emph{Preprint, arXiv:2605.16938}.

\bibitem[{Khazoum et~al.(2026)Khazoum, Fernandes, Krylov, Li, and Deny}]{khazoum2026}
Khazoum, R.; Fernandes, D.; Krylov, A.; Li, Q.; and Deny, S. 2026.
\newblock A Deep Learning Model of Mental Rotation Informed by Interactive {VR} Experiments.
\newblock In \emph{Proceedings of the 43rd International Conference on Machine Learning}.
\newblock ArXiv:2512.13517.

\bibitem[{Lanham et~al.(2023)Lanham, Chen, Radhakrishnan, Steiner, Denison, Hernandez, Li, Durmus, Hubinger, Kernion, Lukosiute, Nguyen, Cheng, Joseph, Schiefer, Rausch, Larson, McCandlish, Kundu, Kadavath, Yang, Henighan, Maxwell, Telleen-Lawton, Hume, Hatfield-Dodds, Kaplan, Brauner, Bowman, and Perez}]{lanham2023}
Lanham, T.; Chen, A.; Radhakrishnan, A.; Steiner, B.; Denison, C.; Hernandez, D.; Li, D.; Durmus, E.; Hubinger, E.; Kernion, J.; Lukosiute, K.; Nguyen, K.; Cheng, N.; Joseph, N.; Schiefer, N.; Rausch, O.; Larson, R.; McCandlish, S.; Kundu, S.; Kadavath, S.; Yang, S.; Henighan, T.; Maxwell, T.; Telleen-Lawton, T.; Hume, T.; Hatfield-Dodds, Z.; Kaplan, J.; Brauner, J.; Bowman, S.~R.; and Perez, E. 2023.
\newblock Measuring Faithfulness in Chain-of-Thought Reasoning.
\newblock \emph{Preprint, arXiv:2307.13702}.

\bibitem[{Lebon(2025)}]{lebon2025}
Lebon, F. 2025.
\newblock Revisiting the Mental Imagery Debate: New Evidence from Aphantasia and Neuroimaging.
\newblock \emph{Preprint, PsyArXiv}.

\bibitem[{Lesigang and Pietschnig(2026)}]{lesigang2026}
Lesigang, J.; and Pietschnig, J. 2026.
\newblock Humans Outperform Multimodal Large Language Models ({MLLMs}) in Non-Verbal Tests of Mental Rotation and Figural Reasoning.
\newblock \emph{Journal of Intelligence}, 14(9): 219.

\bibitem[{Lian et~al.(2025)Lian, Yang, Zhu, Wang, and Zhang}]{lian2025}
Lian, X.; Yang, A.; Zhu, J.; Wang, P.; and Zhang, Y. 2025.
\newblock Imagine in Space: Exploring the Frontier of Spatial Intelligence and Reasoning Efficiency in Vision Language Models.
\newblock \emph{Preprint, arXiv:2511.13782}.

\bibitem[{Mason et~al.(2025)Mason, Gj{\o}lbye, H{\o}jbjerg, T{\v{e}}tkov{\'a}, and Hansen}]{mason2025}
Mason, S.~R.; Gj{\o}lbye, A.; H{\o}jbjerg, P.~C.; T{\v{e}}tkov{\'a}, L.; and Hansen, L.~K. 2025.
\newblock Large Vision Models Can Solve Mental Rotation Problems.
\newblock \emph{Preprint, arXiv:2509.15271}.

\bibitem[{Pfau, Merrill, and Bowman(2024)}]{pfau2024}
Pfau, J.; Merrill, W.; and Bowman, S.~R. 2024.
\newblock Let's Think Dot by Dot: Hidden Computation in Transformer Language Models.
\newblock \emph{Preprint, arXiv:2404.15758}.

\bibitem[{Ren and Zhang(2026)}]{ren2026}
Ren, J.; and Zhang, J. 2026.
\newblock Mental Rotation or Pattern Matching? Representational Structure and Angle-Dependent Behavior in Vision--Language Models.
\newblock In \emph{Proceedings of the Annual Meeting of the Cognitive Science Society}, volume~48.
\newblock \url{https://escholarship.org/uc/item/248567jv}.

\bibitem[{Shojaee et~al.(2025)Shojaee, Mirzadeh, Alizadeh, Horton, Bengio, and Farajtabar}]{shojaee2025}
Shojaee, P.; Mirzadeh, I.; Alizadeh, K.; Horton, M.; Bengio, S.; and Farajtabar, M. 2025.
\newblock The Illusion of Thinking: Understanding the Strengths and Limitations of Reasoning Models via the Lens of Problem Complexity.
\newblock \emph{Preprint, arXiv:2506.06941}.

\bibitem[{Valmeekam et~al.(2026)Valmeekam, Palod, Stechly, Gundawar, and Kambhampati}]{valmeekam2026}
Valmeekam, K.; Palod, V.; Stechly, K.; Gundawar, A.; and Kambhampati, S. 2026.
\newblock Beyond Semantics: The Unreasonable Effectiveness of Reasonless Intermediate Tokens.
\newblock \emph{Transactions on Machine Learning Research, arXiv:2505.13775}.

\bibitem[{Vankov et~al.(2026)Vankov, Adolfi, Heaton, Puebla, and Bowers}]{vankov2026}
Vankov, I.~I.; Adolfi, F.; Heaton, R.~F.; Puebla, G.; and Bowers, J.~S. 2026.
\newblock Correlations without causation do not support claims of human--{LLM} reasoning alignment.
\newblock \emph{Proceedings of the National Academy of Sciences}, 123: e2536362123.

\bibitem[{Wang(2026)}]{wang2026}
Wang, H.-y. 2026.
\newblock Humans Disengage, Reasoning Models Persist: Separating Difficulty Registration from Deliberation Allocation.
\newblock \emph{Preprint, arXiv:2606.26502}.

\bibitem[{Wick(2026)}]{wick2026}
Wick, F. 2026.
\newblock Do vision-language models search like humans? Reasoning tokens as a reaction-time analog in classic visual-search paradigms.
\newblock \emph{Preprint, arXiv:2606.25066}.

\bibitem[{Yang et~al.(2025)Yang, Yu, Chen, Shen, and Gan}]{yang2025}
Yang, Z.; Yu, X.; Chen, D.; Shen, M.; and Gan, C. 2025.
\newblock Machine Mental Imagery: Empower Multimodal Reasoning with Latent Visual Tokens.
\newblock \emph{Preprint, arXiv:2506.17218}.

\end{thebibliography}
\end{document}